\documentclass[letterpaper, 10 pt, conference]{ieeeconf}  

\IEEEoverridecommandlockouts                              

\usepackage[utf8]{inputenc}
\usepackage[T1]{fontenc}

\usepackage{graphics} 
\usepackage{epsfig} 
\usepackage{mathptmx} 
\usepackage{times} 
\usepackage{amsmath} 
\usepackage{physics} 
\usepackage{amssymb}  
\usepackage{bm} 
\usepackage{capt-of} 
\usepackage{xcolor}
\usepackage{booktabs}
\usepackage{cite} 
\usepackage{censor}

\usepackage{xspace}

\usepackage{hyperref}
\definecolor{mydarkblue}{rgb}{0,0.08,0.45}
\hypersetup{
  pdfborder=0 0 0,
  colorlinks=true,
  linkcolor=black,
  citecolor=black,
  filecolor=mydarkblue,
  urlcolor=mydarkblue,
  pdftitle={MemFrontier: Unifying Memory and Exploration for Long-Term Robot Navigation},
  pdfauthor={Xander Yap, Boyang Sun, Esteban Padilla-Cerdio, Sunghwan Hong, Marc Pollefeys, Hermann Blum, Zuria Bauer}
}
\newcommand{\authorhref}[2]{\href{#1}{#2}}

\newcommand{\methodname}{MemFrontier\xspace}

\definecolor{imagesblue}{RGB}{106, 198, 218}

\definecolor{frontiersyellow}{RGB}{234, 206, 104}

\newcommand{\PAR}[1]{\vskip 0pt \noindent{\bf #1~}}
\title{\LARGE \bf
MemFrontier: \\ Unifying Memory and Exploration for Long-Term Robot Navigation
}

\vspace{-10px}
\author{\authorhref{https://xanderyap.com/}{Xander Yap}$^{1}$,
\authorhref{https://boysun045.github.io/boysun-website/}{Boyang Sun}$^{1}$,
\authorhref{https://esteb37.github.io/}{Esteban Padilla-Cerdio}$^{1}$, \\
\authorhref{https://sunghwanhong.github.io/}{Sunghwan Hong}$^{1}$,
\authorhref{https://scholar.google.com/citations?user=YYH0BjEAAAAJ}{Marc Pollefeys}$^{1,2}$,
\authorhref{https://hermannblum.net/}{Hermann Blum}$^{3}$,
\authorhref{https://zuriabauer.com/}{Zuria Bauer}$^{1}$%
\thanks{$^{1}$ETH Zurich, $^{2}$Microsoft Spatial AI Lab, $^{3}$University of Bonn}%
\thanks{This work was supported by DSO National Laboratories under Grant DSOCO24035, the Lamarr Institute, the Robotics Institute Germany, the Horizon Europe programme under grant agreement No. 101298421 (GRAIL project) and the SNSF Advanced Grant 216260}%
\thanks{Contact: {\tt\small xanyap@ethz.ch}}%
\vspace{5pt}
\\ {\normalsize Project page: \url{https://xanderyap.com/memfrontier/}}%
}

\IEEEaftertitletext{%
\vspace{-10pt}
  \vspace{0.3\baselineskip}%
  \noindent\begin{minipage}{\textwidth}
    \centering
    \includegraphics[width=\textwidth]{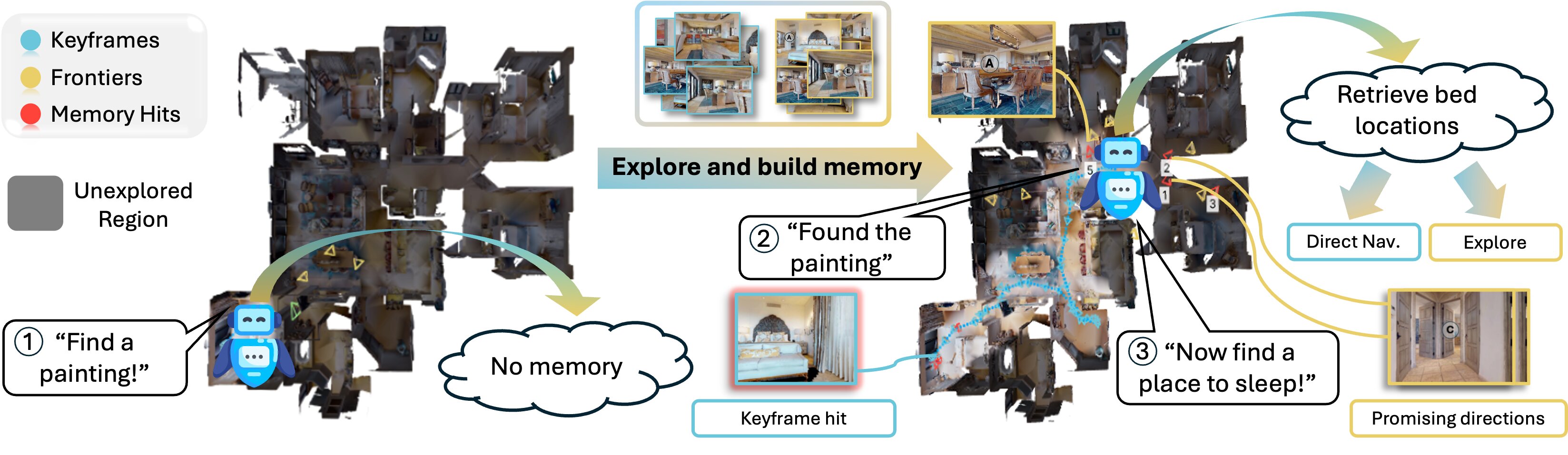}
        \vspace{-13pt}
    \captionof{figure}{\textbf{\methodname.} A single image-based memory supports both target finding and target recall. In an unexplored scene, the agent autonomously navigates to a given goal by evaluating visual frontiers in 2D, and during this exploration it stores \textcolor{imagesblue}{keyframes} and \textcolor{frontiersyellow}{frontiers} in a shared image-space memory. 
    For each subsequent goal, the same evaluation pipeline determines whether to navigate directly to a remembered target or to resume exploration from a remembered, promising direction.}
    \label{fig:teaser}
  \end{minipage}%
  \vspace{0.5\baselineskip}%
}

\begin{document}

\maketitle
\thispagestyle{empty}
\pagestyle{empty}

\begin{abstract}
To find an object, a robot must either search for it by exploring its environment or retrieve useful hints from its past observations. While both cases are usually investigated in isolation, real-world deployments in semi-static environments require robots to continuously switch between the two behaviors: objects can often be found where last seen, yet can also be misplaced or moved without the robot's knowledge.
To enable such seamless switching between search and retrieval, we present MemFrontier, an image-only framework for long-term object-goal navigation in semi-static environments. Unlike approaches that separately use dense 3D maps for exploration and persistent scene graphs for recall, MemFrontier unifies both capabilities in a single queryable visual memory. During exploration, the robot passively stores posed RGB-D keyframes of observed places together with visual frontiers representing unexplored, information-rich directions in a shared embedding space. For each new query, a unified retrieve-and-verify pipeline evaluates both entry types with a vision-language model: matching keyframes are grounded into 3D targets for direct navigation, while unsuccessful retrieval reactivates goal-consistent remembered frontiers to guide continued exploration. On arrival, the robot verifies the target's presence and updates its memory when changes are detected, allowing robust operation in semi-static scenes. MemFrontier requires neither dense reconstruction nor task-specific fine-tuning, and achieves state-of-the-art zero-shot performance while jointly supporting efficient target discovery and reliable revisitation.
\end{abstract}

\section{Introduction}

Finding the correct target in an environment is a fundamental prerequisite for
embodied autonomy~\cite{duan2022surveyembodiedaisimulators}. A service robot deployed in an unfamiliar environment is rarely asked to perform a single task. Over the course of one deployment, it may need to find a meeting room, inspect an appliance, or fetch an
object that was seen earlier in the day~\cite{khanna2024goatbench}. Such a deployment imposes two distinct requirements. The robot must find targets it has never observed, which involves exploring the environment while reasoning about which frontiers are likely to lead to the requested object, and it must recall targets it has already observed and return to them without searching again. 
Both requirements underlie object-goal
navigation~\cite{batra2020objectnavrevisitedevaluationembodied,chaplot2020objectgoalnavigationusing,baumann2026localnav}, object
search~\cite{zhu2016targetdrivenvisualnavigationindoor,ramrakhya2022habitatweblearningembodiedobjectsearch}, and downstream
manipulation~\cite{szot2022habitat20traininghome,chen2025vidbot}.

Existing systems address these two requirements with two separate representations. Target finding is commonly performed by exploration over a dense 3D map
~\cite{Schmid_2020,Dai_2020,chaplot2020learningexploreusingactive}.
Recent work has shown that exploration does not require such a map: FrontierNet~\cite{sun2025frontiernetlearningvisualcues} predicts frontiers and their information gain from a single RGB image, and OpenFrontier~\cite{padillacerdio2026openfrontiergeneralnavigationvisuallanguage} steers these frontiers toward a goal with a  vision-language model (VLM), demonstrating that an object can be found from visual cues alone. 

Finding, however, is only half of the problem: once a goal is reached, OpenFrontier retains nothing, and the next task starts from scratch. This work targets exactly this gap. \textit{\methodname} leverages 2D visual cues for efficient autonomous exploration, and couples this exploration with a queryable memory of previously seen places.
This raises the question of how to store what has already been seen. Many
systems add a persistent memory on top of a
3D representation~\cite{yang20253dmem3dscenememory}, often as an explicit, open-vocabulary 3D scene graph~\cite{gu2023conceptgraphsopenvocabulary3dscene,hughes2022hydrarealtimespatialperception,Werby_2024,huang2026msgnavunleashingpowermultimodal}. These
representations depend on a globally consistent reconstruction that is costly to
build, must be repaired rather than merely rechecked when the scene changes, and fix at build time the vocabulary in which a goal can later be expressed. Prior work shows that this cost is avoidable by 
treating the robot's own posed RGB-D keyframes as a searchable scene memory and recovering 3D targets from stored views without any dense reconstruction~\cite{zhou2026memorymaps3dobject,werby2026keysghierarchicalkeyframebased3d}, training-free, in milliseconds, and without preprocessing. However, Memory over Maps (MoM)~\cite{zhou2026memorymaps3dobject} assumes a fully observed scene, whereas OpenFrontier, as noted above, keeps no memory across goals. Each line of work solves one half of the long-term navigation problem, and each does so in image space.

The central observation of this work is that both parts can share one representation. A keyframe is a posed image, and a frontier is a pose, image with a marked direction and a predicted information gain. Both can be stored in a single memory, embedded in a common space, and evaluated by the same procedure.
\textit{\methodname} builds on this observation. While the agent navigates with OpenFrontier, it passively stores keyframes of what it has observed and frontier entries of where it has not yet been. When a new goal arrives, a single target evaluation pipeline retrieves the most similar entries of both kinds, scores them with a VLM, and acts on the result: a confirmed keyframe is grounded into a 3D target and approached directly, whereas a miss seeds the remembered frontiers back into the explorer, so that exploration resumes from the most goal-consistent direction rather than from scratch. The decision between exploiting memory and exploring further is therefore not a hand-designed rule but the outcome of one retrieve-and-verify step applied to both memory stores. In semi-static environments, memory can become outdated as objects move. We therefore verify on arrival whether the object is still present and explore if it is not, while keeping the memory up to date as the scene changes. Our contributions are:


\begin{itemize}
  \item We present \textit{\methodname}, a unified image-only scene memory in which keyframes and frontiers are embedded into a shared space. The memory is collected passively as a by-product of visual frontier exploration and requires no global 3D model, no reconstruction, and no dedicated mapping phase. 
  \item We introduce an integrated target evaluation pipeline over both stores
that balances per-goal memory exploitation and exploration to stay consistent
with scene changes.
  \item We demonstrate state-of-the-art zero-shot performance without fine-tuning, preprocessing, or a dense 3D reconstruction. 
\end{itemize}

\section{Related Work}

\subsection{Vision-Based Scene Navigation}\label{sec:rw-nav}\label{sec:rw-frontier}

Object-goal navigation~\cite{batra2020objectnavrevisitedevaluationembodied} asks an agent to find an
instance of a given category in an unseen environment from egocentric
observations. It is widely studied on the HM3D ObjectNav
benchmark~\cite{ramakrishnan2021habitatmatterport3ddatasethm3d},
which restricts goals to a small, closed set of categories, and OVON~\cite{yokoyama2024hm3dovondatasetbenchmarkopenvocabulary}
extends this to open-vocabulary category names. Because the target has never been
observed, the task is inseparable from exploration: the agent must decide where to
look next before it can decide whether it has arrived. The first of these decisions
is also studied on its own as active perception, where a robot selects its next view
to localize itself more reliably~\cite{li2025actloc,di2024learning,hanlon2024active},
to bring an inspection target into view~\cite{11696527}, or to obtain the view requested
by a natural-language intent~\cite{sun2026lime}. End-to-end
policies~\cite{wijmans2020ddppolearningnearperfectpointgoal,ramrakhya2022habitatweblearningembodiedobjectsearch} learn
both decisions jointly by mapping observations directly to actions, and are strong
in distribution but data-hungry and brittle under distribution shift, while a recent
empirical study examines which design choices matter in RL-based methods~\cite{wang2026matters}. Modular systems
make the exploration explicit instead, and the dominant primitive for doing so is the frontier.

\begin{figure*}[t]
  \centering
  \vspace{-6pt}\includegraphics[width=0.95\textwidth]{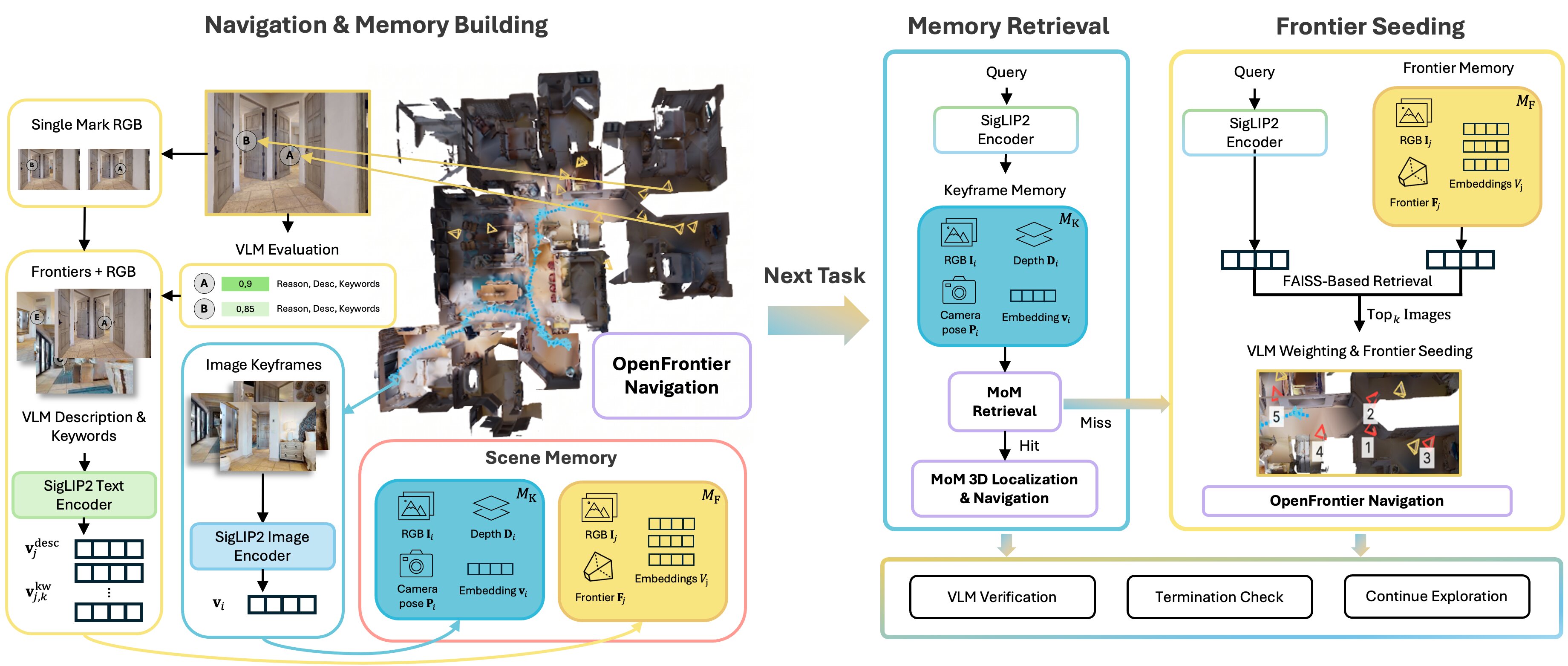}
  \vspace{-7pt}
  \caption{\textbf{System overview.} As the agent navigates to a goal in an
unknown environment with OpenFrontier~\cite{padillacerdio2026openfrontiergeneralnavigationvisuallanguage},
we passively accumulate a scene memory.
\textcolor{imagesblue}{Keyframes} are stored as posed RGB-D frames together with their
SigLIP\,2~\cite{tschannen2025siglip2multilingualvisionlanguage} image embedding, while
\textcolor{frontiersyellow}{frontiers} are stored as a marked RGB image, its pose and
information gain, plus SigLIP\,2 text embeddings of its description and keywords. On a new task, we first query the
\textcolor{imagesblue}{keyframe} store and a confirmed candidate is grounded into a 3D destination and approached
directly, following MoM~\cite{zhou2026memorymaps3dobject}. When the keyframe query misses,
the remembered \textcolor{frontiersyellow}{frontiers} are seeded to guide exploration toward the
most promising regions. In both cases a VLM verifies on arrival that the object
is actually present and a failed check returns the agent to exploration.}
\vspace{-13pt}
  
  \label{fig:pipeline}
\end{figure*}

Frontier-based exploration, introduced by Yamauchi~\cite{yamauchi1997frontier},
drives a robot toward the boundary between explored and unexplored space. Classical
variants greedily choose the frontier that maximizes expected information gain or
minimizes travel cost, and operate over an explicit 3D map such as an occupancy
grid~\cite{hornung2013octomap} or a signed-distance field~\cite{Oleynikova_2017}; early
modular object-goal systems build such a semantic map online and plan over it, at
the cost of maintaining that persistent state~\cite{zhang20233dawareobjectgoalnavigation}.
Two developments followed. First, semantic priors were injected into frontier
selection, still over a map: CoWs on Pasture~\cite{gadre2022cowspasturebaselinesbenchmarks}
guides frontier choice with CLIP similarity to the goal, and Vision-Language Frontier Maps
(VLFM)~\cite{yokoyama2023vlfmvisionlanguagefrontiermaps} queries a vision-language
model over a dense semantic frontier map for the probability that the target lies beyond each
frontier. Second, the map was dropped altogether:
VLMnav~\cite{goetting2024endtoendnavigationvisionlanguage} lets a VLM choose among
candidate actions drawn onto the image, FrontierNet~\cite{sun2025frontiernetlearningvisualcues}
regresses a per-pixel information gain map and frontier directions from a single RGB
image, avoiding any volumetric information gain computation, and
OpenFrontier~\cite{padillacerdio2026openfrontiergeneralnavigationvisuallanguage}
steers these learned frontiers toward a goal with a VLM. Together, these show that both
halves of finding an object, deciding where to look and recognizing the target on
arrival, can be carried out from images alone in a scene the agent has never seen.

Beyond a single category, several benchmarks broaden the goal specification.
Image-goal navigation~\cite{krantz2023navigatingobjectsspecifiedimages} replaces the
category with a photograph of the target, and GOAT-Bench~\cite{khanna2024goatbench}
unifies object category, language, and image goals into a single lifelong benchmark,
testing whether an agent can reuse experience across goals. On GOAT-Bench,
MTU3D~\cite{zhu2025understand3dscenebridging} keeps one spatial memory bank alive
across a whole episode and rederives frontier queries from it online, and
MSGNav~\cite{huang2026msgnavunleashingpowermultimodal} builds a multi-modal 3D
scene graph online and hands a task-relevant subgraph to a VLM at every decision.
In semi-static environments, DynaMem~\cite{liu2025dynamemonlinedynamicspatiosemantic}
maintains a sparse voxel map with vision-language features and deletes voxels that
later observations show to be empty, and \emph{Where Did I Leave My Glasses?}
(WDILMG)~\cite{Bogenberger_2026} keeps a persistent object library across visits
with a probabilistic stationarity score per instance and lets a large language model rank where a
target is likely to be found. These methods either build a persistent map, incurring
a large memory footprint, or depend on the distribution the memory was trained on. In
all of them, what the agent has already seen is kept in a reconstructed structure
rather than in the images themselves, which is the question we turn to next.

\subsection{Scene Memory Reconstruction}\label{sec:rw-memory}

How an agent remembers what it has seen is central to this work. A large body
of work localizes objects by first building an explicit 3D representation of the
scene offline and only then querying it. Feature-lifting
approaches~\cite{huang2023visuallanguagemapsrobot,takmaz2023openmask3dopenvocabulary3dinstance,arnaud2025locate3drealworldobject}
project per-view image features into a reconstructed grid or point cloud,
scene graph methods~\cite{gu2023conceptgraphsopenvocabulary3dscene,hughes2022hydrarealtimespatialperception,Werby_2024,huang2026msgnavunleashingpowermultimodal} add
relational structure on top of that reconstruction, and other systems maintain
geometric memories that are refined over time. What these share is a reliance on
dense 3D reconstruction, which costs significant preprocessing time and per-scene
storage. 3D-Mem~\cite{yang20253dmem3dscenememory} builds
a 3D scene memory including ``memory snapshots'' and ``frontier snapshots'' for embodied
question answering and exploration, explicitly separating what has been seen from
where it is still worth looking, but it still relies on an online 3D object map and therefore incurs a long build time. Image-based keyframe memories
avoid this entirely by storing past observations and retrieving them by similarity.
MoM~\cite{zhou2026memorymaps3dobject} argues
that a set of past views can substitute for a
maintained metric map when the task is to locate a previously seen
target. Its retriever first uses SigLIP\,2~\cite{tschannen2025siglip2multilingualvisionlanguage} to retrieve relevant keyframes in
milliseconds and then applies a reranking and confirmation step with a VLM to
account for fine-grained attributes, achieving strong results on several object retrieval and navigation benchmarks.

\section{Method}

\subsection{Preliminaries}\label{prelim}

We use OpenFrontier~\cite{padillacerdio2026openfrontiergeneralnavigationvisuallanguage} as our underlying exploration system and briefly describe it here. OpenFrontier guides exploration toward a specified goal with visual frontiers, using FrontierNet~\cite{sun2025frontiernetlearningvisualcues} to predict frontiers $\mathbf{F}_j = (\mathbf{X}_j, g_j)$ with
$\mathbf{X}_j = (\mathbf{p}_j, \mathbf{q}_j)$ its 3D position and
orientation and $g_j$ its information gain from images alone. The detected frontiers are then drawn onto the image as labeled marks and passed to a VLM, which scores each for goal relevance, returning a probability $p_j$. Combining this with the predicted information gain yields a final utility $\hat{g}_j$ per frontier. The frontiers $\mathbf{F}_j$ are then managed in a metric-topological graph and periodically updated with the global utility:
\begin{equation}
    u_j = \frac{\hat{g}_j}{\lVert \mathbf{p}_r -\mathbf{p}_j\rVert},
\end{equation}
where $\mathbf{p}_r$ denotes the robot's current position. The robot then navigates to the frontier with the highest $u_j$, favoring frontiers that promise both unexplored space and goal relevance while remaining close by. Finally, OpenFrontier uses an open-vocabulary segmentation model~\cite{carion2026sam3segmentconcepts} to propose a target mask in the robot's RGB observations, and once one is found, its
3D centroid is estimated with depth and camera pose and a new frontier is inserted at a fixed offset in front of
it and given a near-infinite utility, so it immediately takes over as the navigation goal, and success is declared once a VLM verifies the detection.

\subsection{Overview}\label{sec:method-overview}

\methodname builds on OpenFrontier by passively accumulating a memory of what it sees along the way when the agent navigates to a given target in an unknown environment,
which later tasks in the same scene can draw on. 
Our scene memory comprises two stores:

\textit{Keyframe memory:} $M_{\mathrm{K}} = \{(\mathbf{I}_i, \mathbf{D}_i, \mathbf{P}_i, \mathbf{v}_i)\}_{i=1}^{N_{\mathrm{K}}}$,
        where each entry holds an RGB image $\mathbf{I}_i$, depth map
        $\mathbf{D}_i$, camera pose $\mathbf{P}_i$, and the image embedding
        $\mathbf{v}_i$. These let the agent recall objects it has directly
        observed.
        
\textit{Frontier memory:} $M_{\mathrm{F}} = \{(\mathbf{I}_j, \mathbf{F}_j, V_j)\}_{j=1}^{N_{\mathrm{F}}}$,
        where $\mathbf{I}_j$ is the RGB observation in which the frontier was
        detected, annotated with a single mark at the frontier's image location
        so that a VLM can later score it in isolation, $\mathbf{F}_j$ is the
        frontier itself, and $V_j = \{\mathbf{v}_j^{\mathrm{desc}}\} \cup
        \{\mathbf{v}_{j,k}^{\mathrm{kw}}\}_{k=1}^{m_j}$ is an embedding set
        containing embeddings of a textual description of what likely lies beyond the
        frontier and of its $m_j$ keywords. These bias re-exploration toward the
        most promising regions.

On a new task, keyframes are consulted first, since
they point straight at the goal. For retrieval and navigation we follow MoM~\cite{zhou2026memorymaps3dobject}: a confirmed keyframe candidate is grounded into a 3D target and pursued directly.
Whenever the keyframe query misses, the
agent seeds remembered frontiers from memory instead and explores until it finds the target. Upon reaching the goal, success is declared only after a VLM confirms the target object at that location. That is because stored observations may no longer reflect the current scene or the detection may be a false positive from far away, so a rejection sends the agent back to exploration. A summary of the system is shown in Fig.~\ref{fig:pipeline}.

\subsection{Online Memory Construction}\label{sec:method-collection}

Both entry types are gathered passively, as a by-product of OpenFrontier navigation, rather than through a dedicated capture stage, so no extra
observation is taken.

\PAR{Keyframe Entries.} At the start of every navigation step, the current RGB-D observation, an RGB image
$\mathbf{I}_i \in \mathbb{R}^{H \times W \times 3}$ with its depth map
$\mathbf{D}_i \in \mathbb{R}^{H \times W}$, and the camera-to-world pose
$\mathbf{P}_i \in \mathbb{R}^{4 \times 4}$
are offered to the keyframe memory. Storing every frame would
fill the memory with near-duplicate images, so a frame is kept only if it is
novel in pose. If the camera is farther than a translation threshold
$\tau_t$ from all existing keyframe positions, it is accepted as a new location. If it is within $\tau_t$, it is kept only
when its heading is new, namely every nearby keyframe
differs in orientation by more than a rotation threshold $\tau_r$.
Capture therefore runs continuously, but stores sparsely. The accepted keyframes are then embedded via SigLIP\,2's~\cite{tschannen2025siglip2multilingualvisionlanguage} image encoder, and saved as $\mathbf{v}_i$, completing the keyframe memory set $M_{\mathrm{K}}$.

\PAR{Frontier Entries.} A frontier entry is recorded inside the VLM
scoring step OpenFrontier already performs. We extend that set-of-marks
query so that, for every labeled frontier, it returns not only the
goal-relevance probability used for scoring but also a goal-agnostic
description of what likely lies beyond the frontier with a few keywords.
This happens in the same call, so no extra VLM call is incurred.
As one RGB image can contain several marks, we render a separate copy per
mark, each showing only a single mark, and store it as $\mathbf{I}_j$. Alongside it we
keep the frontier itself, $\mathbf{F}_j = (\mathbf{X}_j, g_j)$, with its 3D
position and orientation $\mathbf{X}_j = (\mathbf{p}_j, \mathbf{q}_j)$ and
its information gain $g_j$ inherited from
FrontierNet~\cite{sun2025frontiernetlearningvisualcues}. The description and each keyword are embedded separately with
SigLIP\,2's text encoder into the same shared space as the keyframe image
embeddings, giving the set
$V_j = \{\mathbf{v}_j^{\mathrm{desc}}\} \cup
\{\mathbf{v}_{j,k}^{\mathrm{kw}}\}_{k=1}^{m_j}$ which forms the complete frontier
memory set $M_{\mathrm{F}}$.
Because a frontier lives in both the frontier manager and scene memory,
the two must not drift apart as navigation proceeds, so whenever the manager merges frontiers, the corresponding ones are also updated in memory.

\subsection{Memory Retrieval}\label{sec:method-keyframe}
We closely follow the approach of MoM~\cite{zhou2026memorymaps3dobject}: given a
multimodal goal $q$, we compute its SigLIP\,2 embedding
$\mathbf{e}_q = \phi_{\text{txt}}(q) \in \mathbb{R}^d$ if the goal is specified as text,
or $\mathbf{e}_q = \phi_{\text{img}}(q) \in \mathbb{R}^d$ if it is given as an image, and
retrieve the top-$K$ most similar keyframes by embedding search with
FAISS~\cite{johnson2017billionscalesimilaritysearchgpus}. Each candidate is then verified with a VLM. Unlike MoM, which queries keyframes of a fully explored scene, our memory may cover the environment only partially, so the goal may not have been seen yet. Therefore, we let the VLM return a presence probability $p \in [0,1]$, and assume a positive detection if $p \geq \tau_{\text{vlm}}$ for any candidate. In this case, we adopt MoM's localization and navigation pipeline, grounding the
selected keyframes with SAM\,3~\cite{carion2026sam3segmentconcepts} and back-projecting the masked pixels through the pinhole camera model with the
stored depth $\mathbf{D}_i$ and camera pose $\mathbf{P}_i$ to obtain a 3D
navigation target, which the agent then approaches.

\subsection{Frontier Seeding}\label{sec:method-frontier-mem}

When the keyframe pipeline fails, memory does not have a verified view of the target, but past observations can still indicate promising directions toward it.

\PAR{Fast Retrieval.} The query embedding $\mathbf{e}_q$ from the keyframe
stage is reused here. All
embeddings are $\ell_2$-normalized, so we score each frontier by the best match
between the query and its description and keyword embeddings:
\begin{equation}
s_j \;=\; \max_{\mathbf{v}\in V_j} \mathbf{e}_{q}^{\top}\mathbf{v}.
\label{eq:frontier-score}
\end{equation}
Taking the maximum keeps a frontier competitive when the query matches a single
keyword, which is the common case for object goals.
This step is also why we embed a goal-agnostic text description along with keywords
instead of the marked image. A frontier shows a direction the agent has not yet
entered, so its view shows only the approach and not what lies past it. Matching
that view against a goal therefore compares the wrong thing. A description and its
keywords instead summarize what the frontier leads toward, which is the quantity the goal should be compared against. We keep the $K_\mathrm{F}$
frontiers with the highest $s_j$ as candidates.

\PAR{VLM Scoring.} Each candidate is then verified against the new goal. We take
its stored RGB frame with the single mark, $\mathbf{I}_j$, and present it
to the VLM together with the query $q$, which returns
\begin{equation}
  p_j = \mathrm{VLM}(\mathbf{I}_j, q),
\end{equation}
the probability that the marked direction plausibly leads to the
target.

The similarity $s_j$ is therefore exclusive to retrieval, where it decides which remembered
frontiers are worth verifying, but it never reaches the explorer. Each of the $K_{\mathrm{F}}$ frontier
entries is seeded back into the frontier manager with its viewpoint $\mathbf{X}_j$, its stored gain $g_j$ and the probability $p_j$. From there it is treated exactly like a frontier detected live in the current episode: OpenFrontier combines both scores and ranks all frontiers by their global utility as described in Sec.~\ref{prelim}, so seeded and live frontiers compete on equal terms. Exploration is thus biased toward the remembered, goal-consistent direction rather than starting blind.

\subsection{Target Verification}
\label{sec:targetverification}
As described in Sec.~\ref{prelim}, OpenFrontier verifies the target with a VLM on
arrival. We unify this with keyframe retrieval, reusing the same verification step,
so success is declared only if the object is confirmed on arrival. If instead
$p < \tau_{\text{vlm}}$, we fall back to OpenFrontier exploration, seed frontiers
from memory (Sec.~\ref{sec:method-frontier-mem}), and continue accumulating
keyframes.

\subsection{Static and Semi-Static Environments}

How memory is carried across tasks depends on whether the scene is dynamic.
We write $M_{\mathrm{K}}^{(t)}$ and $M_{\mathrm{F}}^{(t)}$ for the memory that task
$t$ starts from. For \textbf{static environments}, both memory stores are simply extended. Exploration during task $t$ adds to $M_{\mathrm{K}}^{(t)}$ and
$M_{\mathrm{F}}^{(t)}$, so that
$M_{\mathrm{K}}^{(t+1)} \supseteq M_{\mathrm{K}}^{(t)}$ and
$M_{\mathrm{F}}^{(t+1)} \supseteq M_{\mathrm{F}}^{(t)}$. The pose
history is likewise carried over from FrontierNet, so seeded frontiers that have
already been visited are suppressed on their own. This biases navigation toward
promising unexplored areas, which is the right prior when items never move. If
the target has not been found, it is most likely in a region the agent has not
yet seen. For \textbf{semi-static environments}, \label{semi-static}the keyframe memory can become inconsistent with
the current scene in two ways. A retrieved keyframe may show a target that has
since moved, so the VLM verification step on arrival of
Sec.~\ref{sec:targetverification} becomes more important and therefore, if $p < \tau_{\text{vlm}}$, we treat the
memory as stale. Retrieval may also miss entirely, which in a semi-static scene
is uninformative about the target: the object may never have been observed, but
it may equally have been displaced or have appeared since the memory was built.
In both cases we do not extend $M_{\mathrm{K}}^{(t)}$ and $M_{\mathrm{F}}^{(t)}$. Instead, we first seed frontiers from $M_{\mathrm{F}}^{(t)}$
(Sec.~\ref{sec:method-frontier-mem}) and reset the pose history, so the seeded
frontiers are not suppressed and can act as an exploration prior, biasing the search toward promising
areas including explored ones. We then return to the exploration procedure, accumulating a fresh $M_{\mathrm{K}}^{(t+1)}$ and
$M_{\mathrm{F}}^{(t+1)}$ as in Sec.~\ref{sec:method-collection} to account for potential changes in the environment. Earlier memories can be retained or discarded, but
subsequent tasks always query the most recent one.

\subsection{Terminal-State Recovery}\label{sec:method-integration}

Long episodes produce several
failure modes that memory helps with. If the robot is stuck, it
retraces the last few unique keyframes to free itself, and if it has
exhausted its
frontiers, it likewise falls back on the most useful memory. We rerun
the keyframe query of Sec.~\ref{sec:method-keyframe} on the memory built during
the search, relaxing it in three stages and stopping at the first that yields a
target. First, we retrieve top-$K$ candidates; the VLM gates
at $\tau_{\text{vlm}}$, and SAM\,3 grounds the surviving keyframes. Second,
if no candidate passes, the VLM gate is dropped and all $K$ retrieved keyframes
are grounded with SAM\,3 directly. Third, if no keyframe yields a mask, the agent drives to the
    stored camera pose $\mathbf{P}_i$ of the single best SigLIP\,2 match. These mechanisms let memory not only speed up navigation but also supply the best available target when exploration fails.

\section{Experiments and Results}

\begin{table}[t]
  \centering
  \caption{}
  \vspace{-5pt}
  \label{tab:goat}
  \begin{tabular}{l c cc}
    \toprule
    Method & Training-free & SR $\uparrow$ & SPL$\uparrow$ \\
    \midrule
    SenseAct-NN Monolithic~\cite{khanna2024goatbench}      & $\times$   & 12.3 & 6.8  \\
    Modular CLIP on Wheels~\cite{gadre2022cowspasturebaselinesbenchmarks,khanna2024goatbench} & \checkmark & 16.1 & 10.4 \\
    Modular GOAT~\cite{khanna2024goatbench}                & \checkmark & 24.9 & 17.2 \\
    SenseAct-NN Skill Chain~\cite{khanna2024goatbench}     & $\times$   & 29.5 & 11.3 \\
    VLMnav~\cite{goetting2024endtoendnavigationvisionlanguage}                       & \checkmark & 20.1 & 9.6  \\
    DyNaVLM~\cite{ji2025dynavlmzeroshotvisionlanguagenavigation}                           & \checkmark & 25.5 & 10.2 \\
    3D-Mem$^\dagger$~\cite{yang20253dmem3dscenememory}                  & \checkmark & 28.8 & 15.8 \\
    TANGO~\cite{ziliotto2024tangotrainingfreeembodiedai}                         & \checkmark & 32.1 & 16.5 \\
    MTU3D~\cite{zhu2025understand3dscenebridging}                              & $\times$   & 47.2 & 27.7 \\
    MSGNav~\cite{huang2026msgnavunleashingpowermultimodal} & \checkmark & \underline{52.0} & 29.6 \\
    \midrule
        OpenFrontier~\cite{padillacerdio2026openfrontiergeneralnavigationvisuallanguage} & \checkmark & 37.8   & 
    17.3   \\
    \methodname (Qwen3-VL-4B) & \checkmark & 50.8   & 
    \textbf{35.0}   \\
    \methodname (GPT-4o) & \checkmark & \textbf{55.2}   & 
    \underline{34.7}   \\
    \bottomrule
  \end{tabular}
  \par\vspace{3pt}
  {\footnotesize SR and SPL (\%) on the Val Unseen split of GOAT-Bench~\cite{khanna2024goatbench}. Best results are \textbf{bold}, second best \underline{underlined}. $\dagger$ marks results reproduced by~\cite{huang2026msgnavunleashingpowermultimodal}.\par}
  \vspace{-5pt}
\end{table}

\begin{figure}
    \centering
    \includegraphics[width=\linewidth]{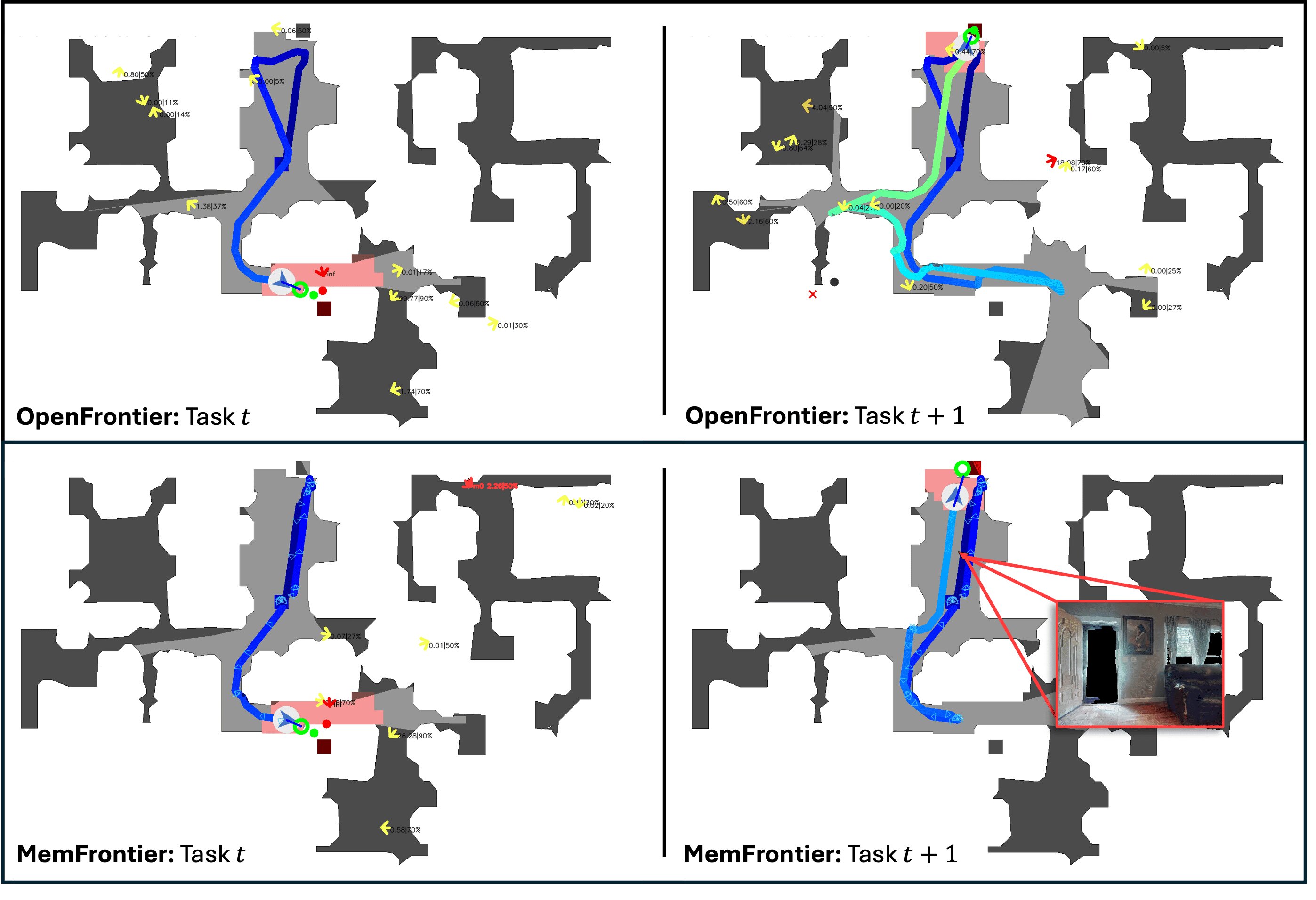}
        \vspace{-21pt}
    \caption{\textbf{Consecutive navigation results} on OpenFrontier and \methodname (Scene: \texttt{BAbdmeyTvMZ}, tasks $t$: ``refrigerator'' and $t+1$: ``picture of a woman in the room, near the curtain and the
couch''). The red region indicates the ground-truth target location and its success region. Both methods explore in task $t$ and find the target. At task $t+1$, \methodname recalls a keyframe from memory and navigates directly to the goal, whereas OpenFrontier explores again and takes a detour to find the target.}
    \label{fig:vsopen}
    \vspace{-15pt}
\end{figure}


\PAR{Experimental Setup.} We evaluate in two simulators: Habitat~\cite{savva2019habitatplatformembodiedai}
and Isaac Sim. In Habitat we benchmark on
GOAT-Bench~\cite{khanna2024goatbench}, and in Isaac Sim we run the semi-static benchmark~\cite{Bogenberger_2026} on
InteriorAgent~\cite{InteriorAgent2025} apartment scenes.
We evaluate navigation performance using the standard metrics Success Rate
(SR, \%) and Success weighted by Path Length (SPL, \%),
and compare against prior trained and training-free methods on GOAT-Bench.
In both simulators, visual frontier detection uses FrontierNet with pretrained weights
from~\cite{sun2025frontiernetlearningvisualcues}, and frontier detection and reasoning run every
six steps. Frontier scoring, target detection, and memory verification use
GPT-4o through its API and scene memory retrieval uses SigLIP\,2~\cite{tschannen2025siglip2multilingualvisionlanguage}.
Low-level navigation in Habitat uses a DD-PPO point-goal
policy~\cite{wijmans2020ddppolearningnearperfectpointgoal} with pretrained weights from
VLFM~\cite{yokoyama2023vlfmvisionlanguagefrontiermaps}, matching the Habitat action space, whereas
Isaac Sim paths are planned with A$^*$~\cite{hart1968formal} on an online-built 2D occupancy grid. We use the same parameters in both environments: the keyframe collection thresholds
are set to $\tau_t = 1.0$\,m and
$\tau_r = 30^\circ$, keyframe memory retrieves
$K = 10$ candidates, and a single presence threshold
$\tau_{\text{vlm}} = 0.7$ gates keyframe verification, the arrival check
and OpenFrontier's own termination test. The only exception is the number of seeded
frontiers, $K_{\mathrm{F}} = 10$ in Habitat and $K_{\mathrm{F}} = 5$ in Isaac Sim due to the difference in scene size. All experiments are conducted on a headless server with
a single NVIDIA RTX 5090 GPU (32\,GB).

\begin{figure}
    \vspace{-5pt}
    \centering
    \includegraphics[width=\linewidth]{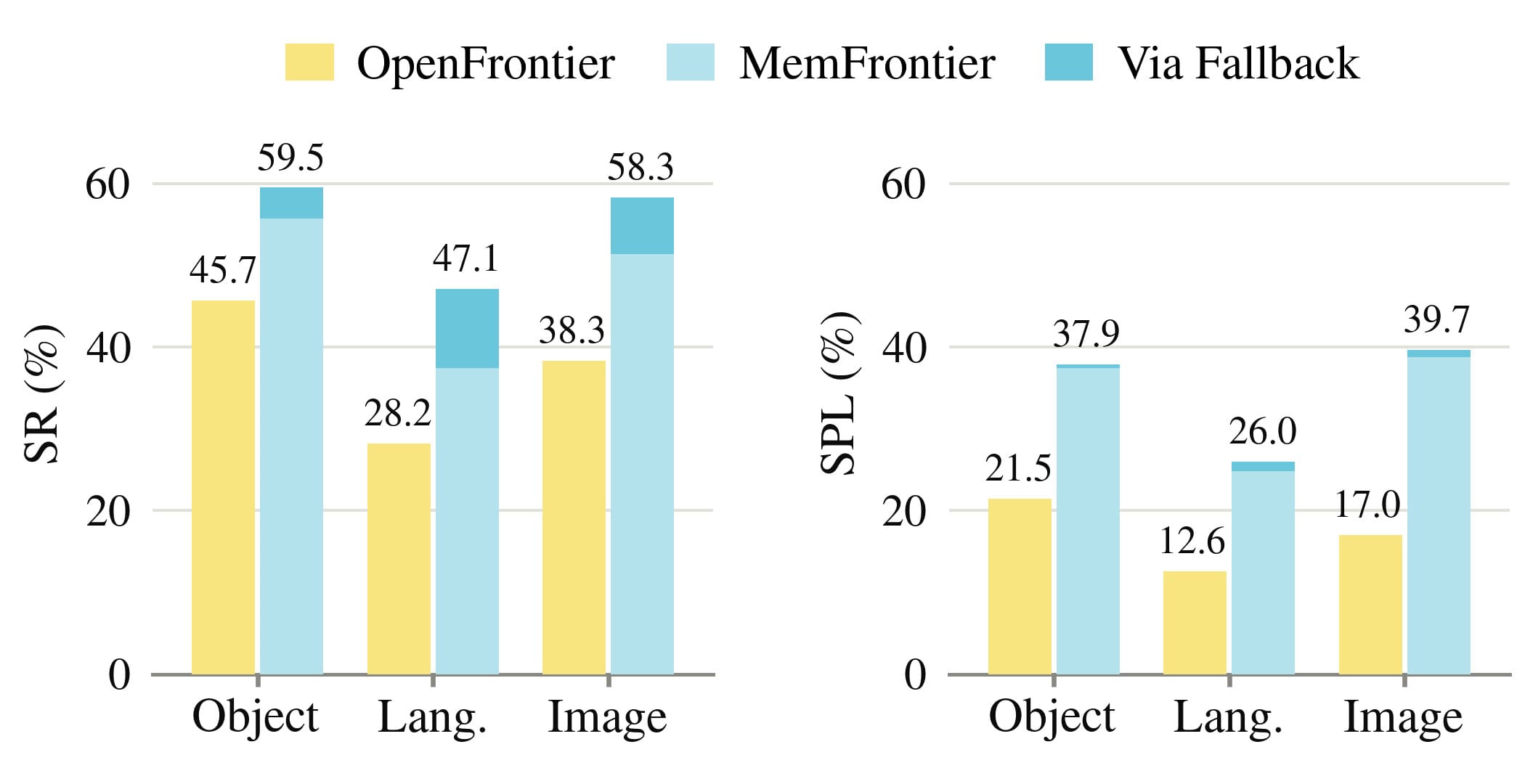}
    \vspace{-25pt}
    \caption{\textbf{Score breakdown by modality on GOAT-Bench~\cite{khanna2024goatbench}.} The dark blue segment is the share of successful subtasks from the fallback mechanism (Sec.~\ref{sec:method-integration}). We compare \methodname against OpenFrontier on SR  and SPL for object category, language, and image subtasks.}
    \label{fig:modality}
    \vspace{-9pt}
\end{figure}

\begin{figure}
    \centering
    \includegraphics[width=\linewidth]{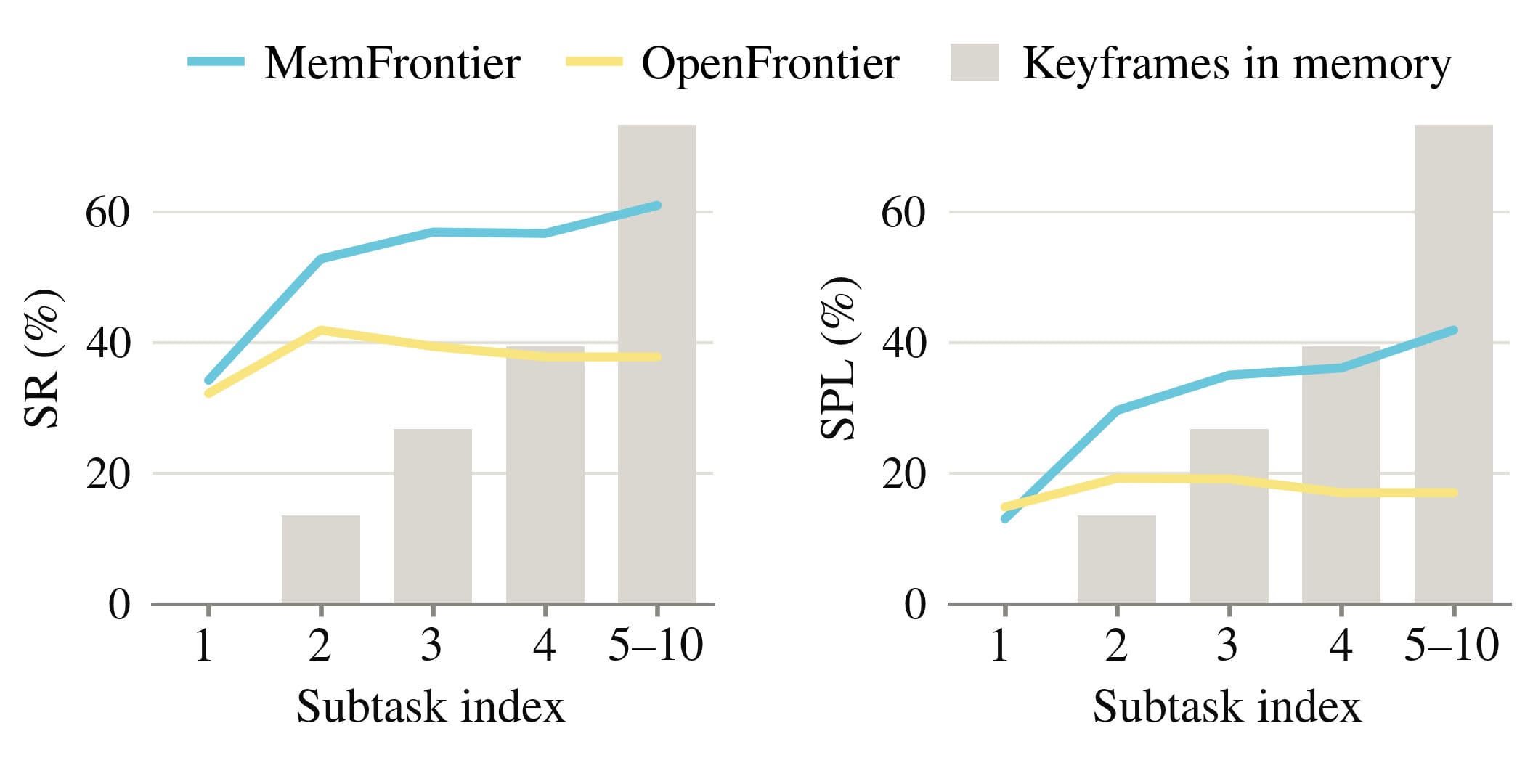}
    \vspace{-25pt}
    \caption{\textbf{Average score over the course of one episode.} Results on GOAT-Bench~\cite{khanna2024goatbench}. The more keyframes we collect, the more memory can be exploited, showing a monotonic increase in SR and SPL. In contrast, pure navigation stays nearly flat for both scores.}
    \label{fig:subtask}
    \vspace{-15pt}
\end{figure}


\PAR{GOAT-Bench Evaluation.} Table~\ref{tab:goat} compares \methodname against prior work on the Val Unseen split of GOAT-Bench~\cite{khanna2024goatbench} (360 episodes, 36 scenes and 2669 total subtasks), which chains object category, language description and image goals within a single episode. Therefore, we persist memory across subtasks and clear it at the start of each episode. Finally, we use the benchmark's official success criterion of stopping within 0.25\,m of
a goal viewpoint. 

Our method outperforms all prior methods in both metrics. It exceeds MSGNav, the
strongest training-free baseline, by 3.2 points in SR and 5.1 points in SPL, and the trained
MTU3D by 8.0 points in SR and 7.0 points in SPL, without maintaining any 3D scene graph or map. We show the importance of memory as we outperform OpenFrontier by 17.4 points in both SR and SPL with the same setup. This gain is largely attributed to the precision of memory recall. Direct keyframe recall accounts for roughly 40\% of all subtasks, and 81.4\% of these stops are correct, compared to 44.6\% for the 35\% of subtasks stopped by the frontier explorer. The remaining 25\% of subtasks end in a fallback. A recalled keyframe was stored from a viewpoint that
already contained the object, so verification runs on a well-framed
view, whereas explorer checks
can fire on awkward viewpoint observations.
We also compare \methodname with OpenFrontier in a qualitative example (Fig.~\ref{fig:vsopen}), where both methods find the target for task $t$ with similar trajectories. However, in the subsequent task $t+1$ in the same episode, OpenFrontier takes a detour before finding the goal, which can also potentially expose the agent to more false positives and completely wrong paths, whereas \methodname navigates to the remembered target immediately.

\begin{table}[t]
  \centering
  \caption{}
  \vspace{-5pt}
  \label{tab:memory_cost}
  \begin{tabular}{l cccc}
    \toprule
    Method & SR$\uparrow$ & Build$\downarrow$ & Memory$\downarrow$ & Avg.Q$\downarrow$  \\
    \midrule
    3D-Mem~\cite{yang20253dmem3dscenememory}                 & 48.3\% & 7.40\,min  & 4.01\,GB & 5.97\,s \\
    MSGNav~\cite{huang2026msgnavunleashingpowermultimodal}   & 62.1\% & 20.63\,min & 26.38\,GB & 7.35\,s \\
    \midrule
    \methodname (Ours)                                       & \textbf{65.5\%} & \textbf{0.78\,min}  & \textbf{2.25\,GB} & \textbf{4.60\,s}  \\
    \bottomrule
  \end{tabular}
  \par\vspace{3pt}
  {\footnotesize Cost breakdown over 4 GOAT-Bench~\cite{khanna2024goatbench} episodes across 4 scenes. We show SR, total map build time and memory accumulated and the average time per memory query. All methods use GPT-4o and best results
are \textbf{bold}.\par}
    \vspace{-16pt}
\end{table}

Fig.~\ref{fig:modality} breaks performance down by modality. Gains are largest on language and image goals. These specify a unique instance rather than a category, so verification depends on fine-grained details that require well-framed viewpoints, which \methodname is more likely to produce. The same mechanism explains the fallback statistics (+3.8 points on object, +9.7 on language and +6.9 on image goals): during exploration a candidate is often the correct instance seen from a viewpoint that may not show all details, so the VLM rejects it. Therefore, the best keyframe in memory can often still recover the instance. Finally, Fig.~\ref{fig:subtask} shows \methodname against OpenFrontier over the
course of an episode. Both methods score almost identically on the first
subtask, which is expected as \methodname reduces to OpenFrontier when the
memory is empty. Once the first keyframes are collected, SR and SPL jump
sharply and continue to rise as the agent sees more of the environment, whereas OpenFrontier stays nearly flat across all subtasks. Therefore, the growth comes from memory rather than
from later subtasks being easier. Memory cost is also minimal for the gain: on average we collect 46 posed RGB-D keyframes by subtask two, which accounts for 100\,MB. Table~\ref{tab:memory_cost} compares construction and retrieval costs against 3D-Mem and MSGNav, which both build a 3D scene representation online, on the same four episodes from four scenes. As a by-product of exploration, our memory only needs a few-millisecond
SigLIP\,2 embedding per entry. This makes it nearly an
order of magnitude faster than either baseline, and at each method's default resolution it also occupies less space. A single query costs similarly across all three methods, but the baselines query their memory throughout the episode, whereas we query only at the start of each subtask and for the fallback.


\PAR{Semi-Static Benchmark Evaluation.} To test the semi-static case, we follow the object-goal navigation benchmark
of WDILMG~\cite{Bogenberger_2026}, which
consists of 60 episodes across eight scenes from the InteriorAgent
dataset~\cite{InteriorAgent2025}. Each episode has two phases. In the first,
the agent has 15\,min in the unmodified scene to build its memory. The scene is
then modified in one of three ways, 20 episodes each, and the agent has 5\,min
to locate the target: the object is left where it was (Known), an instance
absent during the first phase is added (Novel), or the object is moved to another location (Moved). An episode counts as successful if the agent
reports the object and stops within 1.5\,m of it. We deviate from the original
protocol in one aspect: rather than running dedicated exploration in the
    first phase, we let \methodname navigate toward the target as it would in a
normal task, so memory is built passively as described in
Sec.~\ref{sec:method-collection}. The first phase ends as soon as the agent
declares the target found, or when it exhausts its frontiers or the 15\,min
budget. For completeness, we also include the original protocol. We report SR and SPL in
Table~\ref{tab:isaac} against a random baseline,
DynaMem~\cite{liu2025dynamemonlinedynamicspatiosemantic}, and WDILMG~\cite{Bogenberger_2026}. On Known, we raise SR from 65.0\% to 75.0\% at almost equal SPL, showing that keyframe recall matches the efficiency of an explicit map. On Novel we show the largest SR gain ($+$25.0 points), demonstrating superior object finding capabilities but weaker path efficiency as our prior is not as strong as a full map. In the Moved case, our system typically has seen the goal. Thus, a keyframe hit is stale and leads the agent to the old
location first, and only after rejection does the system explore again. This detour explains why
\methodname's SR is higher than WDILMG's (55.0\% vs.\ 50.0\%) while its SPL is lower
(34.7\% vs.\ 43.0\%), as their method heads directly for the most likely locations. Notably, because our first phase searches for the target, it builds a smaller, targeted memory with fewer distractors, leading to higher SR and SPL on Known and Moved than the original protocol ($\dagger$). On Novel, however, our protocol may detect a false positive that ends the first phase early and is then likely retrieved in the second phase, resulting in a slightly lower score than the original protocol.

\begin{figure}
    \centering
    \vspace{-4pt}\includegraphics[width=\linewidth]{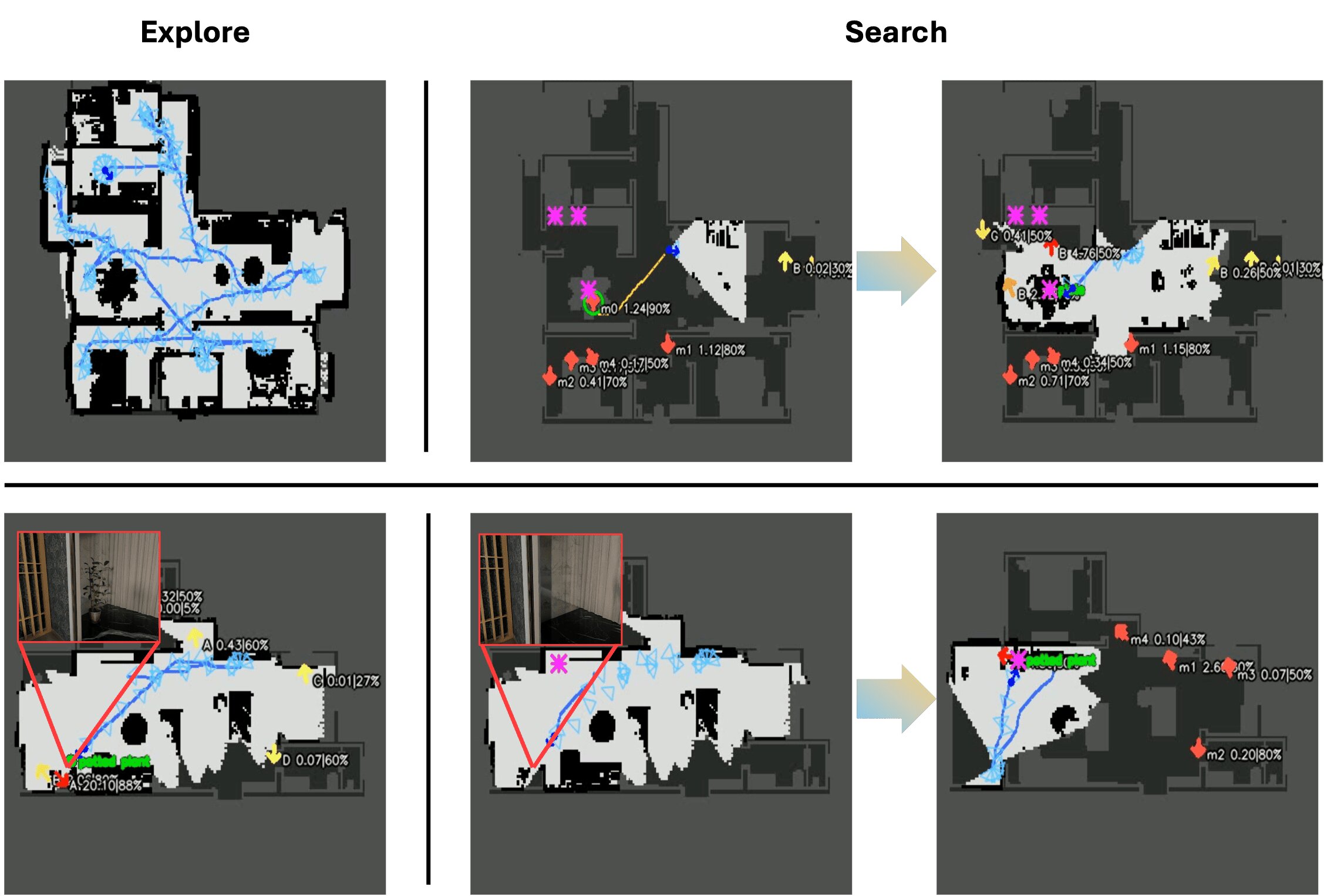}
        \vspace{-19pt}
    \caption{\textbf{Qualitative examples} for the semi-static object navigation
    benchmark. The magenta asterisks mark the ground-truth targets. \textbf{Top (Novel):} The agent explores the entire
    environment, as the goal object is not yet in the scene, and terminates when no
    frontiers are left to explore. In the search phase we navigate to the seeded
    frontier m0 (circled in green, next to a target) and find the object. \textbf{Bottom (Moved):} We find a
    potted plant during the exploration phase and terminate. In the search phase we
    have a keyframe hit and navigate to the spot where the plant was found.
    The plant has since been moved, so the agent explores again and finds it at its
    new location.}
    \label{fig:isaac}
    \vspace{-5pt}
\end{figure}

\begin{table}[t]
  \centering
  \caption{}
  \vspace{-5pt}
  \label{tab:isaac}
  \begin{tabular}{l cc cc cc}
    \toprule
    & \multicolumn{2}{c}{Known} & \multicolumn{2}{c}{Novel} & \multicolumn{2}{c}{Moved} \\
    \cmidrule(lr){2-3} \cmidrule(lr){4-5} \cmidrule(lr){6-7}
    Method & SR$\uparrow$ & SPL$\uparrow$ & SR$\uparrow$ & SPL$\uparrow$ & SR$\uparrow$ & SPL$\uparrow$ \\
    \midrule
    Random                    & 20.0 & 10.0 & 30.0 & 14.0 & 10.0 & 2.0 \\
    DynaMem~\cite{liu2025dynamemonlinedynamicspatiosemantic}    & 45.0 & 36.0 & 20.0 & 11.0 & 25.0 & 24.0 \\
    WDILMG~\cite{Bogenberger_2026}    & \underline{65.0} & \textbf{62.0} & 45.0 & \underline{35.0} & \underline{50.0} & \textbf{43.0} \\
    \midrule
    \methodname{}$^\dagger$ (Ours)                        & 60.0 & 40.6 & \textbf{75.0} & \textbf{38.4} & 45.0 & 19.1 \\
    \methodname (Ours)                      & \textbf{75.0} & \underline{61.3} & \underline{70.0} & 34.3 & \textbf{55.0} & \underline{34.7} \\
    \bottomrule
  \end{tabular}
  \par\vspace{3pt}
  {\footnotesize SR and SPL (\%) on the semi-static benchmark~\cite{Bogenberger_2026}. $\dagger$ uses the baselines' protocol. Best results
are \textbf{bold}, second best \underline{underlined}.\par}
  \vspace{-16pt}
\end{table}

\begin{figure}
    \centering
    \includegraphics[width=\linewidth]{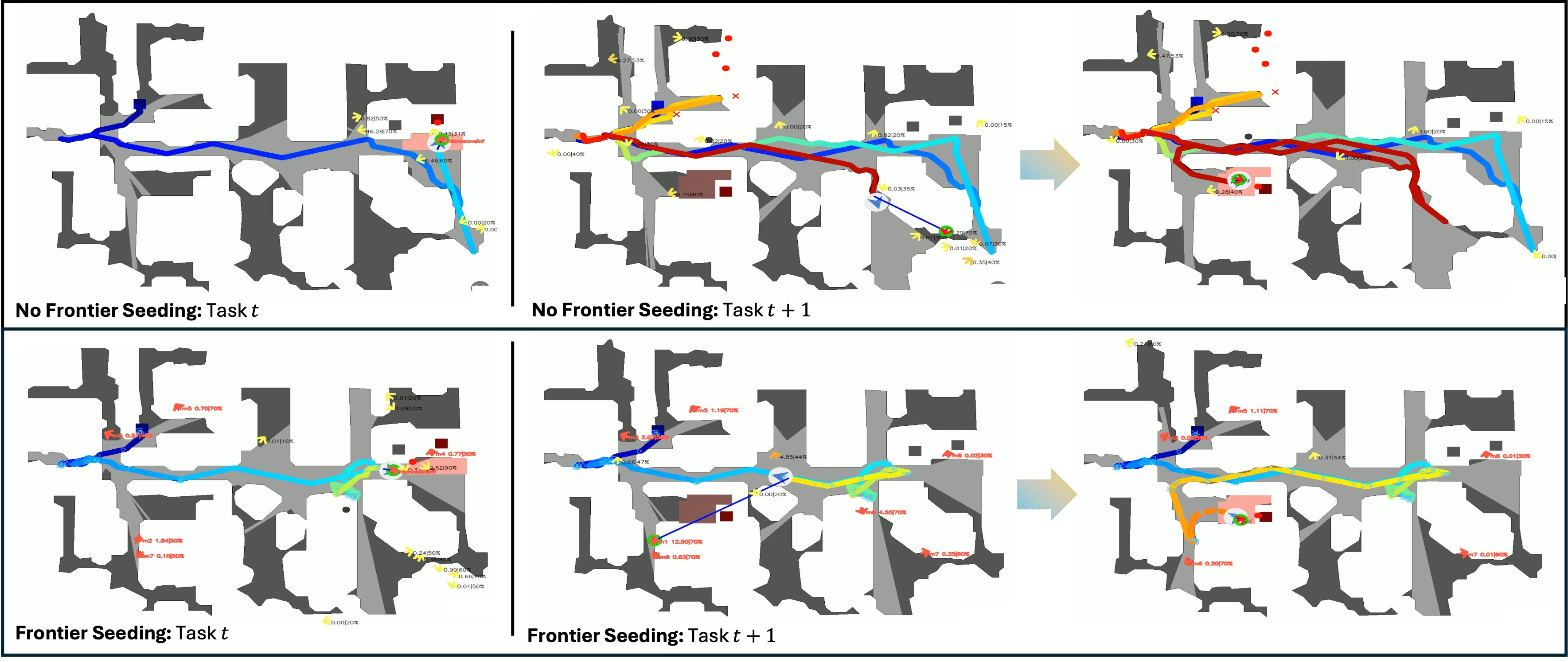}
        \vspace{-19pt}
    \caption{\textbf{Effect of frontier seeding on GOAT-Bench~\cite{khanna2024goatbench}.} We show a qualitative example comparing \methodname with and without frontier seeding (Scene: \texttt{ziup5kvtCCR}, consecutive tasks $t$: ``microwave'' and $t+1$: ``nightstand''). The red region indicates the ground-truth target location and its success
region. With seeding, the agent's navigation is guided toward the seeded frontier m1 (circled in green, at the end of the blue line), which lies near the goal. Without seeding, the
agent sweeps a large part of the scene before it finds the nightstand.}
    \label{fig:seeding}
    \vspace{-15pt}
\end{figure}

\PAR{Ablation.} We ablate two components: frontier seeding from memory, and also the VLM choice.

\paragraph{Frontier Seeding}
We isolate frontier seeding and disable it, so that a failed keyframe query falls back to unbiased exploration. On GOAT-Bench~\cite{khanna2024goatbench} the scores are within noise for both SR and SPL, 55.6\% SR / 34.3\% SPL without seeding against 55.2\% SR / 34.7\% SPL with it. However, failed subtasks contribute zero SPL, so a higher SR should by itself pull SPL up; that SPL instead moves the other way, which indicates that seeded runs reach their goals quicker. A qualitative example can be seen in Fig.~\ref{fig:seeding}. On the Novel split of the semi-static benchmark, frontiers act as re-exploration biases. SR is identical at 70.0\% and seeding raises SPL from 25.0\% to 34.3\%. Fig.~\ref{fig:isaac} shows a direct approach to a frontier next to the goal. We conclude that seeding in general does not hurt, while possibly improving path efficiency.
\paragraph{VLM Sensitivity} We also report results obtained when swapping the VLM for an open-weight model (Qwen3-VL-4B). On GOAT-Bench~\cite{khanna2024goatbench} we observe a decrease in SR ($-$4.4 points) but a minimal increase in SPL ($+$0.3 points). We attribute this to the model's weaker reasoning capabilities, as it accepts goals more readily than GPT-4o, and therefore stops at the wrong target more often, but stops sooner.

\begin{figure}
    \centering
    \includegraphics[width=\linewidth]{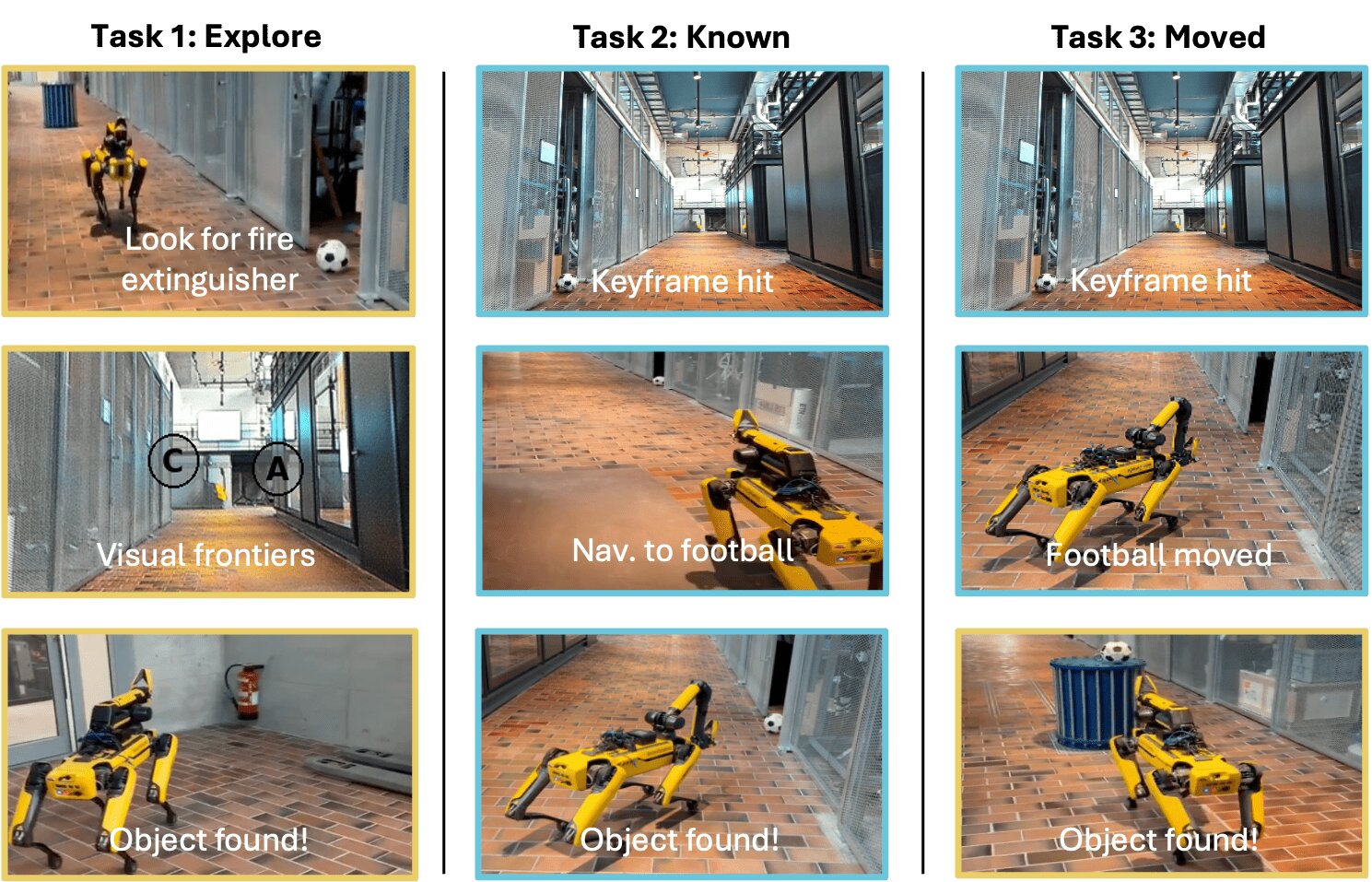}
        \vspace{-18pt}
    \caption{\textbf{Real-World Experiment.} We illustrate a qualitative example
of \methodname. The robot first \textcolor{frontiersyellow}{explores} to find a ``fire extinguisher'' in
task 1, while moving past a football. In the subsequent tasks 2 and 3, we look
for the ``football'' and have a \textcolor{imagesblue}{keyframe hit}. In the Known case, the football was
left where it was and the robot finds it. In the Moved case, the robot also
navigates to the remembered location, but the football was repositioned. The
system detects that the football is missing and continues exploring to find it
at its new location.}
    \label{fig:realworld}
    \vspace{-13pt}
\end{figure}

\PAR{Real-World Experiments.}
We deploy the system on a legged robot (Boston Dynamics Spot) and perform lifelong object navigation tasks. Our system runs on ROS 2, with RGB observations from an arm-mounted camera, depth from Metric3D v2~\cite{hu2024metric3dv2} and camera poses supplied by the robot's onboard visual-inertial odometry. The robot first navigates to a target object, and is then asked to retrieve a second object it observed along the way. We show two scenarios: Known, where the second object remains where it was first seen, and Moved, where it is displaced between the two queries. Fig.~\ref{fig:realworld} shows a qualitative example for both cases.

\section{Limitations}

As described in Sec.~\ref{semi-static}, in semi-static scenes, we collect a new memory whenever the keyframe query misses or is declared stale to account for new objects appearing and stale keyframes. When we choose to retain all previous memories, we can capture the full history of the scene. However, the storage grows with every keyframe miss and becomes impractical
over long horizons.

\section{Conclusion \& Outlook}

We proposed \methodname, which accumulates a unified keyframe and frontier
memory while pursuing each navigation goal, so that later goals in the same
scene can be recalled directly or explored with a prior  over promising
directions, all without a dense 3D reconstruction, task-specific policy
training, or fine-tuning. We show that this design
outperforms prior training-free and trained methods across lifelong multimodal navigation and semi-static benchmarks. Our results suggest that a lightweight, searchable image memory, gathered passively as a
by-product of navigation, is sufficient
to turn an explorer into a lifelong navigation agent. Its storage does grow over long horizons
in semi-static scenes, where every miss or stale hit starts a new
memory while earlier ones are kept. Consolidating the resulting redundancies into a compact long-term store while keeping a
short-term memory for precision is a natural next step.









\bibliographystyle{IEEEtran}
\bibliography{references}

\end{document}